\documentclass[10pt,twocolumn,letterpaper]{article}

\usepackage[pagenumbers]{cvpr} 

\usepackage[OT1]{fontenc}
\usepackage{multirow}
\usepackage{tabularx}
\usepackage{array}
\usepackage{makecell}
\usepackage{colortbl}

\usepackage{algorithm}
\usepackage[noend]{algpseudocode}
\algrenewcommand{\algorithmicrequire}{\textbf{Input:}}
\algrenewcommand{\algorithmiccomment}[1]{\hfill{\footnotesize\color{gray}$\triangleright$~#1}}
\algrenewcommand{\alglinenumber}[1]{\footnotesize\color{gray}#1}
\makeatletter
\def\theHALG@line{\thealgorithm.\arabic{ALG@line}}
\patchcmd{\ALG@doentity}{\item[]\nointerlineskip}{}{}{}
\makeatother

\newcommand{\best}[1]{\textbf{#1}}
\newcommand{\second}[1]{\underline{#1}}
\definecolor{oursrow}{HTML}{E1ECF7}
\newsavebox{\levelbox}
\newlength{\levelleft}
\newlength{\levelright}
\newlength{\levelrate}
\newlength{\levelstretch}
\newcommand{\levelcolumn}[2]{\begin{minipage}[t]{\columnwidth}\centering\vspace{0pt}\setlength{\extrarowheight}{#1}#2\end{minipage}}
\newcommand{\levelmeasure}[3]{%
  \edef\levelcounter{\the\value{table}}%
  \sbox\levelbox{\levelcolumn{#2}{#3}}%
  \setcounter{table}{\levelcounter}%
  \setlength{#1}{\dimexpr\ht\levelbox+\dp\levelbox\relax}}
\newcommand{\levelfit}[3]{%
  \levelmeasure\levelrate{10pt}{#1}%
  \setlength{\levelrate}{\dimexpr\levelrate-#2\relax}%
  \setlength{\levelstretch}{\dimexpr 10pt*\number\dimexpr#3-#2\relax/\number\levelrate\relax}}
\newcommand{\leveltables}[2]{%
  \levelmeasure\levelleft{0pt}{#1}%
  \levelmeasure\levelright{0pt}{#2}%
  \ifdim\levelleft<\levelright
    \levelfit{#1}{\levelleft}{\levelright}%
    \typeout{leveltables stretch \the\levelstretch}%
    \levelcolumn{\levelstretch}{#1}\hfill\levelcolumn{0pt}{#2}%
  \else
    \levelfit{#2}{\levelright}{\levelleft}%
    \typeout{leveltables stretch \the\levelstretch}%
    \levelcolumn{0pt}{#1}\hfill\levelcolumn{\levelstretch}{#2}%
  \fi}
\newcommand{\fittedtabular}[3]{%
  \setlength{\tabcolsep}{0pt}%
  \sbox0{\begin{tabular}{#1}#3\end{tabular}}%
  \setlength{\tabcolsep}{\dimexpr(\columnwidth-\wd0)/(2*#2)\relax}%
  \begin{tabular}{#1}#3\end{tabular}}

\makeatletter
\renewcommand{\paragraph}{\@startsection{paragraph}{4}{\z@}{3pt}{-0.8em}{\normalfont\normalsize\bfseries}}
\makeatother

\definecolor{cvprblue}{rgb}{0.21,0.49,0.74}
\usepackage[pagebackref,breaklinks,colorlinks,allcolors=cvprblue]{hyperref}

\def\confName{CVPR}
\def\confYear{2027}

\title{Relay Forcing: Real-Time Streaming Video Generation at 1.58 NFE}

\author{
Yanzuo Lu\textsuperscript{\rm 1} \quad
Ronglai Zuo\textsuperscript{\rm 1} \quad
Shuiyang Mao\textsuperscript{\rm 2} \quad
Wei Liu\textsuperscript{\rm 2} \quad
Stefanos Zafeiriou\textsuperscript{\rm 1} \quad
Jiankang Deng\textsuperscript{\rm 1} \\\\
\textsuperscript{\rm 1} MVP Lab, Imperial College London \quad
\textsuperscript{\rm 2} Video Rebirth, Singapore
}

\begin{document}
\maketitle
\begin{abstract}
Most recent works on interactive world models distill offline teachers into few-step streaming students through Distribution Matching Distillation (DMD).
However, this distillation is heterogeneous, as DMD must not only reduce steps but also address exposure bias and adapt bidirectional attention over a full clip to causal or windowed attention for generating video chunk by chunk.
To resolve this mismatch, we introduce Relay Forcing, which pretrains a relay teacher in the streaming regime of the student so that DMD is homogeneous and focuses on reducing steps.
In each window, our relay DiT attends bidirectionally over an attention sink, clean relay frames, and noisy targets, passing trailing denoised targets as the next relay frames.
To mitigate exposure bias, we add noise to ground truth history in each window and reconstruct it without gradients to rehearse imperfect context.
We then initialize the student and critics from this teacher and attach a nonlinear trajectory head to unroll eight ODE steps at the floating point operations (FLOPs) of 1.58 relay DiT passes, reported as 1.58 in the number of function evaluations (NFE) per chunk.
Since the trajectory is unrolled rather than collapsed into one step, we apply DMD across all steps and a GAN loss only to the later steps to sharpen details while limiting disruption to scene geometry and camera motion.
On Wan2.2-TI2V-5B and LTX-2.3-22B, Relay Forcing reaches 27.3 and 25.2 FPS with 0.44 and 0.95\,s latency on one H200 GPU, running faster than prior streaming world models and surpassing them in visual quality and camera control on 15 and 60\,s videos.
Our code, data and models are all available at this \href{https://github.com/mvp-ai-lab/Relay-Forcing}{link}.
\end{abstract}
    
\section{Introduction}
\label{sec:intro}

\begin{figure}[t]
  \centering
  \includegraphics[width=\linewidth]{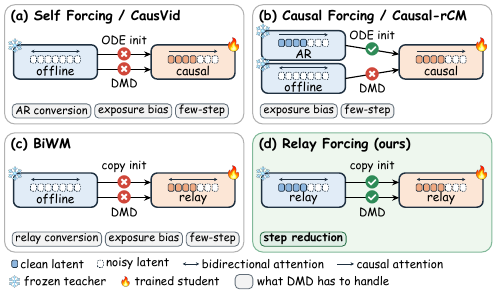}
  \caption{\textbf{Heterogeneous vs.\ homogeneous streaming distillation.}
  In (a, c), distilling a streaming student from an offline teacher forces DMD to adapt attention, handle exposure bias, and reduce steps at once.
  In (b), Causal Forcing and Causal-rCM use an AR teacher only for initialization, while in (d), Relay Forcing uses a relay teacher for both stages so DMD focuses on reducing steps.}
  \label{fig:homogeneous}
\end{figure}

Recent progress in video diffusion transformers (DiTs)~\cite{peebles2023scalable} has enabled high-quality video synthesis, but offline models denoise an entire clip jointly over dozens of steps with bidirectional attention~\cite{ho2022video,blattmann2023align,yang2024cogvideox,kong2025hunyuanvideo,wan2025wan,hacohen2024ltxvideob,hacohen2026ltx2}.
This offline formulation must finish a whole clip before playback and thus delays responses to user inputs in interactive world models, game engines, and talking avatars~\cite{bruce2024genie,alonso2024diffusion,valevski2025diffusion,xiao2025worldmem,sun2026worldplay,zhu2026sanawm,xiong2026voxface}.
To achieve real-time streaming generation, recent methods convert pretrained offline models via Distribution Matching Distillation (DMD)~\cite{yin2024onestep,yin2024improved} into few-step generators that synthesize video chunk by chunk with causal~\cite{yin2025slowa,huang2025selfa,cui2025selfforcinga,zhu2026causal} or windowed~\cite{liu2025rolling,rui2026biwm,ma2026flexforcing} attention.
However, as shown in \cref{fig:homogeneous}, distilling a streaming student from an offline teacher is inherently heterogeneous, as DMD must not only reduce steps but also adapt bidirectional attention over a full clip to causal or windowed attention while handling exposure bias~\cite{ross2011reduction,bengio2015scheduled,ning2024elucidating} from previously generated history.
Although Causal Forcing~\cite{zhu2026causal} and Causal-rCM~\cite{zheng2026causalrcm} use an autoregressive (AR) teacher for student initialization and BiWM~\cite{rui2026biwm} keeps bidirectional attention within each window, all three still use an offline teacher in DMD, whose mismatch with the streaming student can degrade visual quality and camera control.

While CMD~\cite{bandyopadhyay2026contextmatched} aligns the teacher and student in DMD with a block causal teacher, block causal attention stops history tokens from attending to new targets, so history features cannot adapt to target motion and camera control can suffer, as shown in \cref{sec:ablations}.
To achieve homogeneous distillation with windowed bidirectional attention instead, we introduce \textbf{Relay Forcing}, which pretrains a relay teacher in the student regime so DMD focuses on reducing steps.
To this end, we propose \textbf{bidirectional relay continuation}, where in each window our relay DiT jointly attends over an attention sink~\cite{xiao2024efficient}, clean relay frames, and noisy targets, passing trailing denoised targets as the next relay frames.

Training this relay teacher only on clean ground truth history, however, leaves it vulnerable to exposure bias when conditioned on previously generated history frames at inference.
Resampling Forcing~\cite{guo2025endtoend} mitigates this bias by noising ground truth history and reconstructing it without gradients along a sequential chain, where block causal attention allows later targets to reuse history representations.
In our bidirectional relay windows, by contrast, history representations depend on the targets of each window and are not reusable, so this sequential chain does not apply.
Inspired by this idea of noising and reconstructing history, we propose \textbf{self history rehearsal}, which independently reconstructs the history of each window from noisy ground truth.

We then initialize the student and both DMD critics from this relay teacher and use DMD to reduce sampling steps.
One-step generation~\cite{zhang2024sfv,lin2025diffusion,lin2025autoregressive} can hurt complex motion and visual quality, whereas Trajectory Distribution Matching (TDM)~\cite{luo2025learning} and multi-step DMD variants~\cite{fan2026phased,li2026tritd} run a full backbone pass per step and raise latency.
In offline models that denoise an entire video jointly, the latents of all frames change at every denoising step.
In our relay setting, however, we generate only a short chunk at a time while the sink and relay frames in each window stay fixed as history across the target denoising steps.
This makes features more reusable across steps and motivates using them to reduce the cost of multi-step generation.
Recent works reuse features from one backbone pass to predict multiple steps with a lightweight head~\cite{cai2024medusa,li2025eagle3,chen2026dflash,nie2026transition}.
In particular, Parallel Decoding Distillation (PDD)~\cite{shaul2026parallel} regresses teacher velocities for several steps in one pass with parallel linear layers, but as these layers share one final backbone feature, their Euler updates collapse into a single linear map.
To model nonlinear interactions across steps in one head pass, we propose \textbf{unrolled trajectory distribution matching}, using a trajectory head that fuses features from multiple relay DiT blocks~\cite{li2025eagle3} to unroll eight ordinary differential equation (ODE) steps from one pass.
All eight steps then require the floating point operations (FLOPs) of 1.58 relay DiT passes, which we report as 1.58 in the number of function evaluations (NFE) per chunk.
Since the trajectory is explicitly unrolled rather than collapsed into one step, we can flexibly schedule supervision across the steps.
We thus apply DMD to all steps and a generative adversarial network (GAN) loss~\cite{sauer2024adversarial,yin2024improved,lin2025diffusion,lin2025autoregressive} only to the later steps to sharpen fine visual details while limiting disruption to scene geometry and camera motion.

In summary, we make four main contributions.
\begin{itemize}
  \item We propose Relay Forcing, a homogeneous streaming distillation framework that pretrains a relay teacher with windowed bidirectional attention in the student regime so that DMD focuses on reducing sampling steps.
  \item We introduce self history rehearsal, which independently reconstructs the history of each relay window from noisy ground truth to mitigate exposure bias before distillation.
  \item We propose unrolled trajectory distribution matching, which pairs one relay DiT pass with a lightweight nonlinear trajectory head to unroll eight ODE steps at 1.58 NFE while applying DMD across all steps and GAN supervision only to the later steps of the trajectory.
  \item On Wan2.2-TI2V-5B~\cite{wan2025wan} and LTX-2.3-22B~\cite{hacohen2026ltx2}, Relay Forcing reaches 27.3 and 25.2 FPS with 0.44 and 0.95\,s latency on one H200 GPU, outperforming prior streaming world models on SANA-WM-Bench~\cite{zhu2026sanawm} in speed, visual quality, and camera control for 15 and 60\,s videos.
\end{itemize}

\section{Related Work}
\label{sec:related_work}

\begin{figure*}[t]\centering
\includegraphics[width=\linewidth]{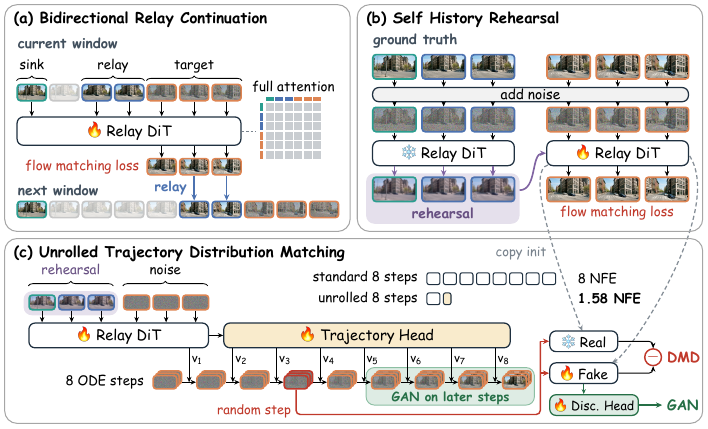}
\vspace{-0.6cm}
\caption{\textbf{Overview of Relay Forcing.}
\textbf{(a)}~In each window, full attention spans the sink, relay, and target frames, the trailing denoised targets become the next relay, and earlier frames except the sink are dropped.
\textbf{(b)}~We add noise to ground truth history per window, reconstruct it without gradients, and train the relay DiT to denoise the targets given this rehearsed history.
\textbf{(c)}~From this rehearsal and target noise, one relay DiT pass predicts $v_1$ and the trajectory head predicts $v_2,\dots,v_8$ across eight ODE steps at a cost of 1.58 NFE. Both DMD critics are initialized from the relay DiT trained in (b). As the trajectory is unrolled, we can flexibly apply DMD at a random step and the GAN loss only to the later steps to sharpen fine visual details while limiting disruption to the scene geometry and camera motion.}
\vspace{-0.2cm}
\label{fig:overview}\end{figure*}

\paragraph{Streaming Video Generation.}
Offline diffusion models synthesize whole clips jointly~\cite{ho2022video,blattmann2023align,yang2024cogvideox,kong2025hunyuanvideo,wan2025wan,hacohen2024ltxvideob,hacohen2026ltx2}, while interactive applications require streaming models~\cite{bruce2024genie,alonso2024diffusion,valevski2025diffusion,sun2026worldplay,xiong2026voxface} that autoregressively predict tokens~\cite{villegas2023phenaki,kondratyuk2024videopoet,liu2025infinitystar} or chunks~\cite{harvey2022flexible,song2025historyguided,jin2024pyramidal,deng2025autoregressive,gao2025ca2vdm,chen2026sanavideo,bai2026causality}, or vary frame noise as in Diffusion Forcing~\cite{chen2024diffusiona} and rolling schedules~\cite{kim2024fifodiffusion,ruhe2024rolling,liu2025rolling,liu2026streaming,zou2026hiar}.
For real-time generation, CausVid~\cite{yin2025slowa}, Self Forcing~\cite{huang2025selfa}, AAPT~\cite{lin2025autoregressive}, and follow-ups~\cite{xu2026direct,gao2026rolloutmarginal,lu2025reward,yang2025longlivea,yuan2026helios,feng2026streamdiffusionv2,yang2026onestep,ge2026salta,li2026aad1,cai2026mode} train causal students, with Causal Forcing~\cite{zhu2026causal} and Causal-rCM~\cite{zheng2026causalrcm} initializing from causal teachers and CMD~\cite{bandyopadhyay2026contextmatched} using one in DMD, while StreamDiT~\cite{kodaira2026streamdit}, BiWM~\cite{rui2026biwm}, Flex-Forcing~\cite{ma2026flexforcing}, and Speculative Sampling~\cite{huang2026speculative} use bidirectional windows.
To mitigate exposure bias~\cite{ross2011reduction,bengio2015scheduled,ning2024elucidating}, prior works train on generated or perturbed histories~\cite{li2026mixflow,po2025bagger,guo2025endtoend,cui2025selfforcinga,li2025stable,yu2026videomirai,wang2026selfaligned} or add sinks and memory~\cite{zhang2025frame,xiao2024efficient,yesiltepe2026infinityrope,chen2026context,xiao2025worldmem}.
Our relay teacher uses a sink, relay windows, and history rehearsal for homogeneous DMD.

\paragraph{Few-Step Distillation.}
To cut sampling steps, prior methods shorten or straighten ODE trajectories~\cite{salimans2022progressive,liu2023flow}, consistency models~\cite{song2023consistency,luo2023latent,wang2024phased,ren2024hypersd,lu2025simplifying,zheng2026large} and flow maps~\cite{kim2024consistency,boffi2024flow,frans2025one,geng2025mean,sabour2025align,gu2026anyflow} learn direct predictors, and score or adversarial distillation~\cite{yin2024onestep,yin2024improved,luo2023diffinstruct,zhou2024score,fan2026phased,sauer2024adversarial,sauer2024fast,zhou2024adversarial,luadversarial} aligns output distributions across image and video domains~\cite{wang2023videolcm,zhai2024motion,li2024t2vturbo,zhang2024sfv,lin2025diffusion,nie2026transition,feng2026parametric}.
While TDM~\cite{luo2025learning} and TriTD~\cite{li2026tritd} supervise multi-step student trajectories at the cost of a full backbone pass per step, $\pi$-Flow~\cite{chen2026piflow} and PDD~\cite{shaul2026parallel} predict several steps per pass via a lightweight policy or parallel linear layers that regress teacher velocities.
Instead of velocity regression, we unroll eight ODE steps at 1.58 NFE with a nonlinear trajectory head on the relay DiT and supervise the trajectory with DMD across all steps and a GAN loss only on the later denoising steps.

\paragraph{Parallel and Speculative Decoding.}
Language models accelerate decoding by predicting or verifying multiple tokens~\cite{stern2018blockwise,gloeckle2024better,arriola2025block,leviathan2023fast,chen2023accelerating,li2024eagle}, using parallel heads in Medusa~\cite{cai2024medusa}, feature fusion in EAGLE-3~\cite{li2025eagle3}, and block diffusion in DFlash~\cite{chen2026dflash}.
In diffusion models, prior works parallelize solver steps~\cite{shih2023parallel,chen2024accelerating,bai2026driffusion}, apply speculative sampling~\cite{debortoli2025accelerated,soen2026accelerating,bullo2026accelerating,hu2026speculative}, or cut step cost via pipelining, caching, and sparse attention~\cite{bandyopadhyay2025block,ye2026fast,nan2026accelerating,ma2026flow,lv2026light,le2026dsa,kodaira2025streamdiffusion}.
Our trajectory head instead fuses relay DiT features to predict the remaining velocities without verification, as DMD directly supervises the unrolled steps.

\section{Relay Forcing}
\label{sec:method}

As shown in \cref{fig:overview}, Relay Forcing first pretrains a relay teacher in the streaming regime with bidirectional relay continuation in \cref{sec:relay_continuation} and self history rehearsal in \cref{sec:history_rehearsal}, and then distills an eight-step student at 1.58 NFE via unrolled trajectory distribution matching in \cref{sec:trajectory_dmd}.

\subsection{Bidirectional Relay Continuation}
\label{sec:relay_continuation}

Given an initial image, a text prompt, and a stream of camera poses, an interactive world model generates video latents chunk by chunk.
In \cref{fig:overview}(a), our relay DiT processes one sliding window $w \ge 1$ at a time by concatenating a fixed attention sink $S$~\cite{xiao2024efficient} starting with the initial image, clean relay frames $R_w$ with $R_1 = \varnothing$, and noisy targets $X_w^t$ of chunk $X_w$ at timestep $t$.
Within each window, the relay DiT applies bidirectional attention across $(S, R_w, X_w^t)$ so that the representations of $S$ and $R_w$ adapt to the current targets and their camera motion.
Once $X_w^t$ is denoised into $\hat{X}_w$, its trailing frames are passed to the next window as $R_{w+1}$ and earlier frames except the sink $S$ are dropped, keeping the window length bounded.
Since global frame indices would push the temporal offset from $S$ to $(R_w, X_w^t)$ beyond the offline pretraining range as $w$ grows, we compute temporal rotary position embeddings~\cite{su2024roformer} from consecutive local frame indices starting at zero in each window.

During training, $R_w$ for $w > 1$ consists of the trailing frames of the ground truth chunk $X_{w-1}$, and the ground truth history $H_w = (S, R_w)$ stays clean at timestep $0$ to condition the window.
For the target chunk $X_w$, we sample $t \in [0, 1]$ and Gaussian noise $\epsilon \sim \mathcal{N}(0, I)$ to form the noisy targets $X_w^t = (1 - t) X_w + t \epsilon$.
Given the history $H_w$ and the text and camera conditioning $c_w$ of window $w$, the relay DiT predicts the target velocity $v_\theta(X_w^t, t \mid H_w, c_w)$ and is trained with the flow matching objective~\cite{lipman2023flow,liu2023flow},
\begin{equation}
  \mathcal{L}_{\text{FM}} = \mathbb{E}_{w, t, \epsilon} \left\| v_\theta(X_w^t, t \mid H_w, c_w) - (\epsilon - X_w) \right\|_2^2 .
  \label{eq:fm}
\end{equation}
At inference, $R_w$ for $w > 1$ instead takes the trailing frames of the previously generated chunk $\hat{X}_{w-1}$, and integrating $\mathrm{d}X_w^t / \mathrm{d}t = v_\theta(X_w^t, t \mid H_w, c_w)$ from $X_w^1 \sim \mathcal{N}(0, I)$ at $t = 1$ down to $t = 0$ yields the denoised target chunk $\hat{X}_w$.

\subsection{Self History Rehearsal}
\label{sec:history_rehearsal}

In \cref{fig:overview}(b), our self history rehearsal mitigates exposure bias~\cite{ross2011reduction,ning2024elucidating} by reconstructing the history of each window independently from noisy ground truth, since the bidirectional representations of $H_w$ depend on the targets of each window and cannot be reused along a sequential chain~\cite{guo2025endtoend}.
For $w > 1$, we sample $\tau \in [0, 1]$ and $\epsilon_h \sim \mathcal{N}(0, I)$ to perturb $H_w$ into $H_w^\tau = (1 - \tau) H_w + \tau \epsilon_h$, while setting $\tau = 0$ for the initial image in $S$ to keep it clean.
Omitting the target chunk and keeping only the text prompt and history camera poses as $\bar{c}_w$, we pass $H_w^\tau$ through the relay DiT to reconstruct $H_w$ without gradients in one step,
\begin{equation}
  \tilde{H}_w = H_w^\tau - \tau \, \mathrm{sg}\!\left(v_\theta(H_w^\tau, \tau \mid \bar{c}_w)\right) ,
  \label{eq:rehearsal}
\end{equation}
where $\mathrm{sg}(\cdot)$ stops gradients and $\tilde{H}_1 = H_1$.
We then replace $H_w$ in \cref{eq:fm} with the rehearsed history $\tilde{H}_w$ at timestep $0$ to train the relay teacher with imperfect context.

\subsection{Unrolled Trajectory Distribution Matching}
\label{sec:trajectory_dmd}

\begin{figure}[t]\centering
\includegraphics[width=\linewidth]{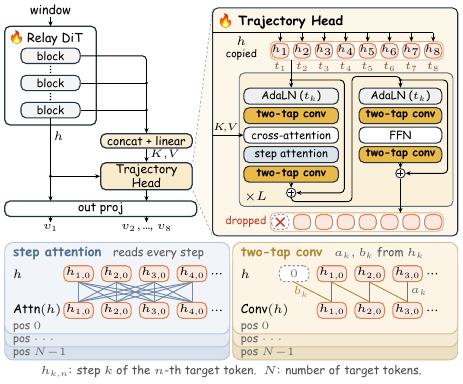}
\caption{\textbf{Architecture of the trajectory head.}
Features fused across several relay DiT blocks form $(K,V)$ for cross-attention, while the final backbone feature $h$ is copied into $h_1,\dots,h_8$ for timesteps $t_1,\dots,t_8$.
Across $L$ layers, each target token mixes steps via step attention and dynamic two-tap convolutions with weights $(a_k,b_k)$ from $h_k$.
The output projection then maps $h$ to $v_1$ and the refined $h_2,\dots,h_8$ to $v_2,\dots,v_8$ while dropping $h_1$.}
\label{fig:trajectory_head}\end{figure}

In \cref{fig:overview}(c), we initialize the student and both DMD critics~\cite{yin2024onestep,yin2024improved} from the relay teacher of \cref{sec:history_rehearsal} and distill a 4-step student with vanilla DMD before attaching the trajectory head.
Given $\tilde{H}_w$ and $c_w$ of window $w$, one relay DiT pass on $X_w^1 \sim \mathcal{N}(0, I)$ at $t_1 = 1$ yields intermediate block features and the final target feature $h$.
Rather than projecting $h$ with parallel linear layers~\cite{shaul2026parallel}, our trajectory head in \cref{fig:trajectory_head} concatenates and linearly projects features from several relay DiT blocks~\cite{li2025eagle3,chen2026dflash} into $(K, V)$.
It copies $h$ into $h_1, \dots, h_8$ for timesteps $1 = t_1 > \dots > t_8 > t_9 = 0$ and refines them across $L$ layers.
In each layer, $h_1, \dots, h_8$ pass through two residual blocks, where the first queries $(K, V)$ via cross-attention and mixes all eight steps per target token $n$ via step attention, and the second applies a feed-forward network (FFN).
Within each residual block, adaptive layer normalization (AdaLN)~\cite{peebles2023scalable} modulates $h_k$ by $t_k$.
Before and after the main operators, dynamic two-tap convolutions~\cite{incoai2026dflash} predict $(a_{k,n}, b_{k,n})$ from $h_{k,n}$ to output $a_{k,n} \odot h_{k,n} + b_{k,n} \odot h_{k-1,n}$ with $h_{0,n} = 0$.
After the $L$ layers, the shared output projection of the relay DiT predicts $v_1$ from $h$ and $v_2, \dots, v_8$ from the refined $h_2, \dots, h_8$, while $h_1$ is dropped.
With the head adding 0.58 NFE in FLOPs, we avoid feeding $X_w^{t_k}$ back into the relay DiT for low latency and instead unroll $\hat{X}_w = X_w^{t_9}$ via eight Euler updates,
\begin{equation}
  X_w^{t_{k+1}} = X_w^{t_k} - (t_k - t_{k+1}) v_k, \quad k = 1, \dots, 8 .
  \label{eq:unroll}
\end{equation}

At step $k$, $v_k$ gives the clean estimate $\hat{X}_{w,k} = X_w^{t_k} - t_k v_k$, so we can schedule supervision across the eight steps.
In each training iteration, we sample a step $k \in \{1, \dots, 8\}$ and compute the DMD gradient on $\hat{X}_{w,k}$ under $\tilde{H}_w$ and $c_w$ using the frozen real critic and the fake critic fitted across all steps.
To sharpen visual details at the later steps while limiting disruption to scene geometry and camera motion, we apply a non-saturating GAN loss only for $k \in \{5, \dots, 8\}$, using a discriminator head on the fake critic~\cite{yin2024improved} to distinguish noised $\hat{X}_{w,k}$ from noised ground truth $X_w$.

\section{Experiments}

\begin{table*}[t]
  \centering
  \caption{\textbf{Quantitative comparison at the 15\,s horizon.} We compare streaming world models on the Simple and Hard splits. NFE counts the DiT passes per chunk, including clean passes for the key-value (KV) cache and both classifier-free guidance branches, and our head adds 0.58 of a relay DiT pass in FLOPs. Frames per second (FPS) and latency are measured on one H200 GPU at 960$\times$544 resolution with streaming variational autoencoder (VAE) decoding. FPS measures sustained throughput, and latency is the time to generate and decode one chunk, the minimum delay before a new control signal takes effect. Best and second best results per base model are in \textbf{bold} and \underline{underlined}.}
  \label{tab:quant_15s}
  \small
  \setlength{\tabcolsep}{2.75pt}
  \begin{tabular}{llccccccccccc}
    \toprule
    \multirow{2}{*}[-0.6ex]{\textbf{Base Model}} & \multirow{2}{*}[-0.6ex]{\textbf{Method}} & \multirow{2}{*}[-0.6ex]{\textbf{NFE}$\downarrow$} & \multirow{2}{*}[-0.6ex]{\textbf{FPS}$\uparrow$} & \multirow{2}{*}[-0.6ex]{\textbf{Latency}$\downarrow$} & \multicolumn{2}{c}{\textbf{VBench}$\uparrow$} & \multicolumn{2}{c}{\textbf{RotErr}$\downarrow$} & \multicolumn{2}{c}{\textbf{TransErr}$\downarrow$} & \multicolumn{2}{c}{\textbf{CamMC}$\downarrow$} \\
    \cmidrule(lr){6-7} \cmidrule(lr){8-9} \cmidrule(lr){10-11} \cmidrule(lr){12-13}
    & & & & & Simple & Hard & Simple & Hard & Simple & Hard & Simple & Hard \\
    \midrule
    \multirow{4}{*}{Wan2.2-TI2V-5B}
    & Astronex-World 1.0~\cite{zhou2026astronexworld} & 18 & 5.5 & 5.90\,s & 80.35 & 80.84 & 2.786 & 10.670 & 0.809 & 0.861 & 0.821 & 0.949 \\
    & ReWorld-5B~\cite{chen2026reworld} & \second{5} & 11.8 & 1.36\,s & 81.12 & \second{81.88} & \second{1.156} & \second{2.509} & 0.256 & 0.351 & 0.261 & 0.368 \\
    & SolarWM-5B~\cite{huang2026solarwm} & \second{5} & \second{12.8} & \second{0.98\,s} & \second{81.18} & 80.85 & 1.552 & 3.332 & \second{0.227} & \second{0.295} & \second{0.239} & \second{0.320} \\
    \rowcolor{oursrow} \cellcolor{white} & \textbf{Relay Forcing (Ours)} & \best{1.58} & \best{27.3} & \best{0.44\,s} & \best{82.48} & \best{82.02} & \best{0.547} & \best{1.082} & \best{0.124} & \best{0.143} & \best{0.128} & \best{0.151} \\
    \midrule
    \multirow{4}{*}{LTX-2.3-22B}
    & AlayaWorld v1.1~\cite{alayaworldteam2026alayaworld} & 8 & 5.0 & 6.49\,s & 81.16 & 81.07 & 1.806 & 5.786 & 0.418 & 0.583 & 0.432 & 0.631 \\
    & HelixWorld Preview~\cite{ke2026helixworld} & 7 & \second{14.6} & \second{2.33\,s} & 81.11 & 81.25 & 1.368 & \second{1.459} & \second{0.148} & \second{0.178} & \second{0.161} & \second{0.189} \\
    & Echo-WM Flash~\cite{zhang2026echowm} & \second{5} & 10.4 & 2.38\,s & \second{81.92} & \second{82.31} & \second{0.531} & 1.862 & 0.206 & 0.276 & 0.207 & 0.285 \\
    \rowcolor{oursrow} \cellcolor{white} & \textbf{Relay Forcing (Ours)} & \best{1.58} & \best{25.2} & \best{0.95\,s} & \best{82.00} & \best{82.37} & \best{0.486} & \best{1.177} & \best{0.143} & \best{0.159} & \best{0.144} & \best{0.165} \\
    \bottomrule
  \end{tabular}
\end{table*}

\begin{figure*}[t]
  \begin{minipage}[t]{\columnwidth}
    \centering
    \vspace{0pt}
    \captionof{table}{\textbf{Quantitative comparison at the 60\,s horizon.} We evaluate the streaming world models in \cref{tab:quant_15s} over 60\,s rollouts and average each metric across the Simple and Hard splits. Best and second best results per base model are marked in the same way.}
    \label{tab:quant_60s}
    \small
    \setlength{\tabcolsep}{1.65pt}
    \begin{tabular}{lcccc}
      \toprule
      \textbf{Method} & \textbf{VBench}$\uparrow$ & \textbf{RotErr}$\downarrow$ & \textbf{TransErr}$\downarrow$ & \textbf{CamMC}$\downarrow$ \\
      \midrule
      \multicolumn{5}{l}{\textit{\color{gray}Wan2.2-TI2V-5B}} \\
      Astronex-World 1.0 & 76.72 & 26.29 & 2.48 & 2.65 \\
      ReWorld-5B & \second{77.24} & \second{6.77} & \second{1.66} & \second{1.70} \\
      SolarWM-5B & 74.27 & 26.83 & 2.21 & 2.41 \\
      \rowcolor{oursrow} \textbf{Relay Forcing} & \best{77.98} & \best{6.62} & \best{1.41} & \best{1.45} \\
      \midrule
      \multicolumn{5}{l}{\textit{\color{gray}LTX-2.3-22B}} \\
      AlayaWorld v1.1 & 79.57 & 19.60 & 2.15 & 2.28 \\
      HelixWorld Preview & 78.60 & 14.30 & \second{1.49} & \second{1.61} \\
      Echo-WM Flash & \second{80.79} & \second{12.11} & 1.73 & 1.80 \\
      \rowcolor{oursrow} \textbf{Relay Forcing} & \best{81.36} & \best{8.58} & \best{1.37} & \best{1.44} \\
      \bottomrule
    \end{tabular}
  \end{minipage}\hfill
  \begin{minipage}[t]{\columnwidth}
    \centering
    \vspace{0pt}
    \includegraphics[width=\linewidth]{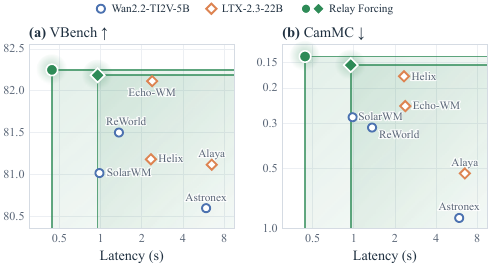}
    \captionof{figure}{\textbf{Latency against quality at the 15\,s horizon.} We average the metrics in \cref{tab:quant_15s} over the Simple and Hard splits and plot (a)~VBench and (b)~CamMC against latency. For each base model, the green line and shaded region mark the area dominated by Relay Forcing, enclosing all prior streaming methods.}
    \label{fig:pareto}
  \end{minipage}
\end{figure*}

\subsection{Setup}

We build Relay Forcing on Wan2.2-TI2V-5B~\cite{wan2025wan} and LTX-2.3-22B~\cite{hacohen2026ltx2} using the SolarWM training data~\cite{huang2026solarwm}.
Each relay teacher starts from a bidirectional offline model with camera control, taken from SolarWM-5B~\cite{huang2026solarwm} on Wan2.2-TI2V-5B and trained by us on LTX-2.3-22B.
In each sliding window, we keep one sink frame and generate three target latent frames per chunk, conditioned on three relay frames on Wan2.2-TI2V-5B and two on LTX-2.3-22B.
We pretrain the teacher as in \cref{sec:relay_continuation,sec:history_rehearsal} and distill a 4-step student with vanilla DMD before attaching a 5-layer head on Wan2.2-TI2V-5B and a 7-layer head on LTX-2.3-22B that fuse features from eight relay DiT blocks as in \cref{sec:trajectory_dmd}.
Further details are in the supplementary material, and we will publicly release our code and model weights.

In our experiments, we follow SANA-WM-Bench~\cite{zhu2026sanawm} to evaluate all models at the 15\,s and 60\,s horizons over 80 Simple and 80 Hard test cases, each providing an initial frame, a text prompt, and an input camera trajectory.
This benchmark measures visual quality with the VBench overall quality score~\cite{huang2024vbenchb} and estimates camera poses from each generated video with $\pi^3$~\cite{wang2026p3}, aligning them to the input camera trajectory to compute rotation error (RotErr), translation error (TransErr), and camera motion consistency (CamMC) on the full camera pose matrix $[R\mid t]$.

\subsection{Quantitative Results}

At the 15\,s horizon in \cref{tab:quant_15s}, Relay Forcing improves both speed and generation quality over prior streaming world models.
Existing methods require 5 to 18 NFE per chunk to avoid quality degradation at low step counts, whereas our model unrolls eight steps with one relay DiT pass and the trajectory head at 1.58 NFE.
It reaches 27.3 and 25.2 FPS with 0.44 and 0.95\,s latency and dominates every baseline in \cref{fig:pareto}.
Relay Forcing also achieves the highest VBench and lowest RotErr, TransErr, and CamMC on both splits and base models, cutting CamMC on Wan2.2-TI2V-5B nearly in half over SolarWM-5B trained on the same data.
On the Hard split, our model reduces RotErr from 2.509 for ReWorld-5B to 1.082 on Wan2.2-TI2V-5B and from 1.459 for HelixWorld Preview to 1.177 on LTX-2.3-22B.

Over the 60\,s rollouts in \cref{tab:quant_60s}, prediction errors accumulate across windows as each new chunk conditions on history frames generated by the model itself.
Although every streaming method degrades over a full minute, Relay Forcing maintains the best results on all four metrics for both base models.
On LTX-2.3-22B, it reaches 81.36 VBench and 1.44 CamMC while lowering RotErr from 12.11 for Echo-WM Flash to 8.58.
It also leads on Wan2.2-TI2V-5B in VBench at 77.98 and in CamMC at 1.45, while its RotErr of 6.62 narrowly beats 6.77 for ReWorld-5B and is about a quarter of the 26.83 for SolarWM-5B.

\subsection{Qualitative Results}

\begin{figure*}[t]
  \centering
  \includegraphics[width=\linewidth]{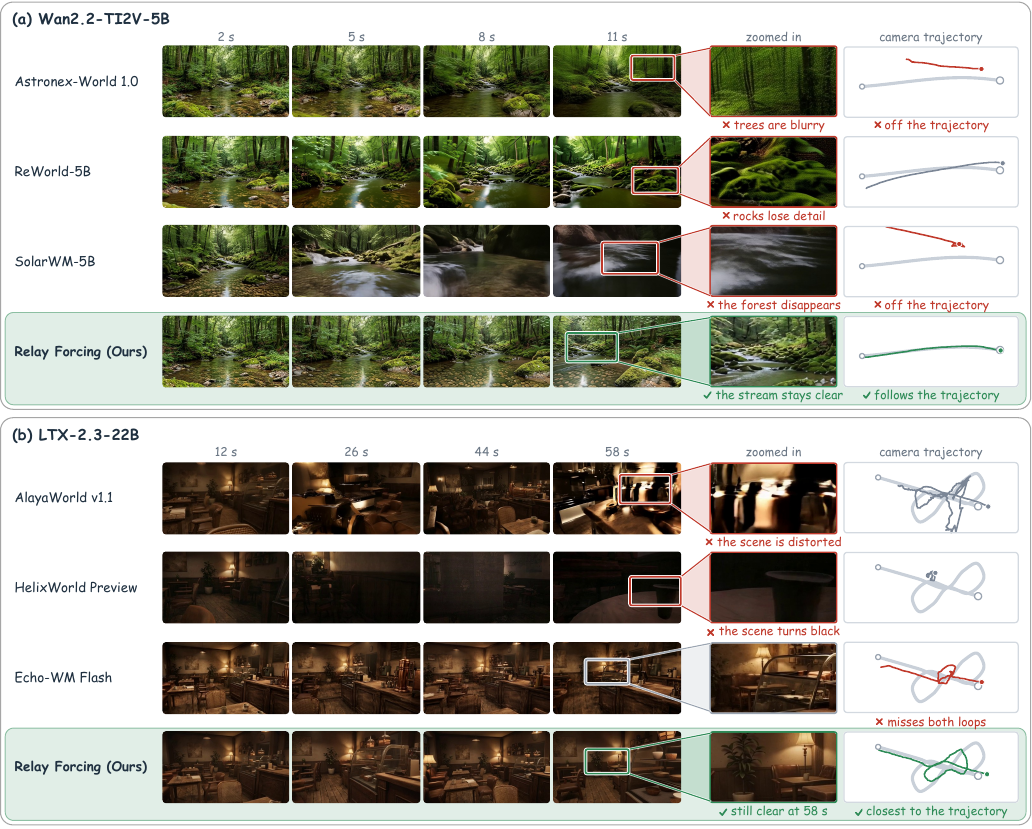}
  \caption{\textbf{Qualitative comparison.} We demonstrate (a)~15\,s streaming generation on Wan2.2-TI2V-5B and (b)~60\,s streaming generation on LTX-2.3-22B. In each camera trajectory plot, the thick gray line from the small open circle to the large open circle is the input camera trajectory, and the thin line ending at the solid dot is the trajectory estimated from the generated video using $\pi^3$~\cite{wang2026p3}.}
  \label{fig:qualitative}
\end{figure*}

\Cref{fig:qualitative} illustrates how baseline failures manifest as either visual degradation or trajectory drift across both horizons.
In the 15\,s forest stream of \cref{fig:qualitative}(a), Astronex-World 1.0 blurs the trees by 11\,s and leaves the input trajectory, ReWorld-5B loses detail on the rocks, and SolarWM-5B deviates from the camera trajectory until the forest leaves view.
Accumulated error over the 60\,s cafe rollout in \cref{fig:qualitative}(b) distorts the scene by 58\,s in AlayaWorld v1.1 and causes HelixWorld Preview to collapse into black frames.
While Echo-WM Flash maintains sharp visuals throughout the full minute, it misses both loops of the input trajectory, consistent with its high VBench of 80.79 and elevated 12.11 RotErr in \cref{tab:quant_60s}.
Relay Forcing preserves visual clarity across both horizons, following the input trajectory in (a) and staying closest to the input camera trajectory in (b).

\subsection{User Studies}

\begin{figure*}[t]
  \centering
  \includegraphics[width=\linewidth]{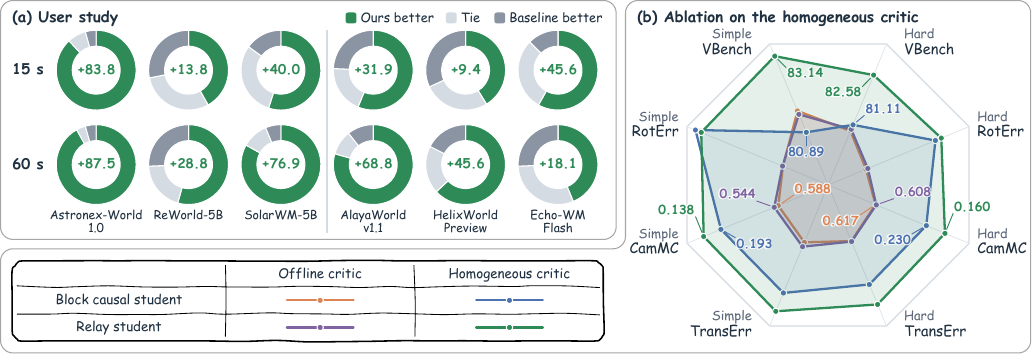}
  \vspace{-0.3cm}
  \caption{\textbf{User study and ablation on the homogeneous critic.}
  \textbf{(a)}~On Wan2.2-TI2V-5B and LTX-2.3-22B, we compare 15\,s and 60\,s videos of Relay Forcing with the three baselines per base model over 160 prompts. The number in each ring is the net win rate, the percentage of prompts where raters prefer Relay Forcing minus that for the baseline, with ties included in the total.
  \textbf{(b)}~We evaluate 4-step vanilla DMD students before attaching the trajectory head. A homogeneous critic shares the attention of the student. On each axis, farther from the center indicates better results, so the RotErr, TransErr, and CamMC axes are reversed. These three axes also use a log scale.}
  \vspace{-0.25cm}
  \label{fig:user_critic}
\end{figure*}

To complement automated metrics with human evaluation, we conduct a user study in \cref{fig:user_critic}(a) across all six baselines at 15\,s and 60\,s over 160 prompts and two random seeds per prompt.
Raters compare paired videos on camera accuracy, visual quality, scene consistency, and prompt alignment, counting a win or loss only when both seeds agree and a tie otherwise.
Human preference yields a positive net win rate across all 12 comparisons and aligns with the 15\,s metrics, peaking at 83.8\% over Astronex-World 1.0 and narrowing to 13.8\% and 9.4\% over ReWorld-5B and HelixWorld Preview.
As rollouts extend from 15\,s to 60\,s, accumulated drift in the baselines widens our margin in five of the six comparisons, rising from 40.0\% to 76.9\% over SolarWM-5B, from 31.9\% to 68.8\% over AlayaWorld v1.1, and from 9.4\% to 45.6\% over HelixWorld Preview.
Against Echo-WM Flash, our net win rate narrows from 45.6\% to 18.1\% as this baseline model maintains high visual quality over the 60\,s rollouts despite larger camera pose errors.

\begin{figure*}[t]
  \captionsetup[table]{position=top}%
  \leveltables{%
    \captionof{table}{\textbf{Ablation on teacher formulation.} We vary window attention and history training across 4-step vanilla DMD students.}
    \label{tab:abl_teacher}
    {\footnotesize\input{tables/ablation_teacher}}}{%
    \captionof{table}{\textbf{Ablation on the trajectory head.} Each variant removes or replaces one component of the trajectory head in \cref{fig:trajectory_head}.}
    \label{tab:abl_head}
    {\footnotesize\input{tables/ablation_head}}}
\end{figure*}

\begin{figure*}[t]
  \captionsetup[table]{position=top}%
  \begin{minipage}[t]{\columnwidth}
    \centering
    \vspace{0pt}
    \captionof{table}{\textbf{Ablation on trajectory unrolling.} Starting from the 4-step vanilla DMD student, other rows use DMD and GAN.}
    \label{tab:abl_fewstep}
    {\footnotesize\input{tables/ablation_fewstep}}
    \par\vspace{8pt}
    \captionof{table}{\textbf{Ablation on the adversarial schedule.} We vary which steps, numbered in sampling order, receive the GAN loss.}
    \label{tab:abl_gan}
    {\footnotesize\input{tables/ablation_gan}}
  \end{minipage}\hfill
  \begin{minipage}[t]{\columnwidth}
    \centering
    \vspace{0pt}
    \includegraphics[width=\linewidth]{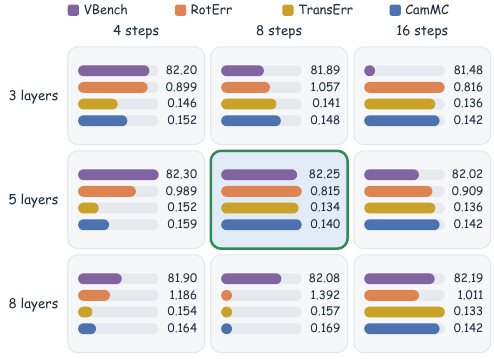}
    \captionof{figure}{\textbf{Ablation on head scaling.} Each bar shows a metric relative to its worst and best values across the nine settings, so a longer bar indicates a better result. The cell outlined in green is our default configuration with five layers and eight unrolled steps.}
    \label{fig:head_grid}
  \end{minipage}
\end{figure*}

\subsection{Ablation Studies}
\label{sec:ablations}

All ablations use Wan2.2-TI2V-5B at 15\,s, plus 60\,s in \cref{tab:abl_teacher,tab:abl_gan}, averaging both splits outside \cref{fig:user_critic}(b).

\paragraph{Ablation on the homogeneous critic.}
We first evaluate the teacher and student mismatch in streaming DMD over three training seeds in \cref{fig:user_critic}(b), initializing each 4-step vanilla DMD student from its streaming teacher at the same budget.
With an offline critic that attends over a full clip rather than streaming windows, camera control degrades for both students, with mean RotErr above 8 and our CamMC on the Simple and Hard splits at $0.544\pm0.184$ and $0.608\pm0.239$.
Using the streaming teacher as a homogeneous critic instead cuts mean RotErr below 1 for both students and our CamMC to $0.138\pm0.012$ and $0.160\pm0.006$.
In this homogeneous regime, where the block causal setup follows CMD~\cite{bandyopadhyay2026contextmatched}, our relay student surpasses the 80.89 and 81.11 VBench of the block causal student with $83.14\pm0.05$ and $82.58\pm0.15$ and lowers CamMC on the Hard split from $0.230\pm0.028$ to $0.160\pm0.006$.
On the Simple split, the block causal student reaches a lower RotErr of 0.638 than our 0.756, though its VBench drops from 81.52 to 80.89.

\paragraph{Ablation on teacher formulation.}
In \cref{tab:abl_teacher}, we evaluate the 4-step vanilla DMD student from each teacher at 15\,s and 60\,s to separate window attention from history training.
Bidirectional relay continuation under self history rehearsal cuts CamMC from 0.212 for block causal attention~\cite{zhu2026causal,zheng2026causalrcm,bandyopadhyay2026contextmatched} to 0.149 at 15\,s and from 2.09 to 1.80 at 60\,s, as history tokens attend to new targets in each window and adapt to their camera motion.
When the relay teacher is trained on clean ground truth history, exposure bias drops VBench to 80.68 and 73.44 while CamMC rises to 0.169 and 1.94.
Although Resampling Forcing~\cite{guo2025endtoend} recovers 82.51 and 78.65 VBench and lowers CamMC to 0.151 and 1.81, unrolling its sequential chain across relay windows costs extra passes and couples history features to earlier targets.
By reconstructing noisy history in one step per window, self history rehearsal avoids this coupling and reaches the highest VBench of 82.86 and 78.83.

\paragraph{Ablation on the trajectory head.}
\Cref{tab:abl_head} examines how each component of our trajectory head affects visual quality and camera control.
Parallel linear layers~\cite{shaul2026parallel} on the final feature $h$ recover 82.27 VBench over 79.50 for 1-step DMD, but they give the worst camera control at 1.084 RotErr and 0.169 CamMC, as the eight Euler updates collapse into a linear combination of $h$ and the initial noise.
Without step attention or dynamic two-tap convolutions, VBench drops to 81.92 and 81.80 while RotErr increases to 0.914 and 1.008, showing that both operators are needed to model nonlinear interactions across the eight unrolled steps.
When cross-attention reads only the last relay DiT block, RotErr rises from 0.815 to 0.985 and CamMC from 0.140 to 0.151 despite 82.35 VBench, as the head loses intermediate features from earlier relay DiT blocks in the backbone.

\paragraph{Ablation on trajectory unrolling.}
We next compare our model with the 1-step, 2-step, and 4-step students in \cref{tab:abl_fewstep}.
Collapsing the 4-step vanilla DMD student to one step drops VBench from 82.86 to 79.50 and raises CamMC to 0.194.
At 1.58 NFE, a 34-layer single-step head reaches 81.59 VBench with 1.051 RotErr and 0.167 CamMC.
While the 2-step and 4-step + GAN models recover 82.38 and 82.25 VBench, GAN on coarse steps degrades RotErr to 2.034 and 1.855 and CamMC to 0.210 and 0.192.
Our 5-layer head instead trades 0.61 VBench against the 4-step student to cut its 0.943 RotErr and 0.149 CamMC to 0.815 and 0.140.

\paragraph{Ablation on the adversarial schedule.}
In \cref{tab:abl_gan}, explicit trajectory unrolling lets us vary which denoising steps receive the GAN loss at 15\,s and 60\,s.
Compared with DMD alone at 81.50 and 76.16 VBench, adversarial supervision under any schedule sharpens details and improves visual quality at both horizons.
Applying GAN across steps 1 to 8 reaches 0.139 CamMC at 15\,s, but over 60\,s it limits VBench to 77.20 and raises CamMC to 1.59, while supervising steps 1 to 4 yields 1.50 CamMC at 60\,s.
Steps 5 to 8 instead lift 60\,s VBench to 77.98 without degrading the 1.46 CamMC of DMD alone, as restricting the GAN loss to later low-noise steps refines local detail without perturbing the global layout and camera motion of early steps.

\paragraph{Ablation on head scaling.}
In \cref{fig:head_grid}, we vary head depth and unrolled steps across nine settings to balance model capacity and step discretization.
At 8 steps, increasing depth from 3 to 5 layers improves all four metrics, whereas 8 layers degrades RotErr at every step count and raises 8-step CamMC to 0.169.
Across all three depths, unrolling 4 steps remains too coarse in TransErr and CamMC despite 82.30 VBench at 5 layers.
Extending the schedule to 16 steps saturates at 0.142 CamMC across all depths without surpassing the 82.25 VBench and 0.140 CamMC of 5 layers and 8 steps, as all unrolled steps query a single relay DiT pass.

\section{Conclusion}

We presented Relay Forcing, a homogeneous distillation framework that aligns the teacher and streaming student so DMD focuses on reducing steps.
In each window, bidirectional relay continuation attends over a sink, clean relay frames, and noisy targets, while self history rehearsal reconstructs noisy history per window to mitigate exposure bias.
From this teacher, unrolled trajectory distribution matching pairs one relay DiT pass with our trajectory head to unroll eight steps at 1.58 NFE with GAN on the later steps.

\paragraph{Limitations and future work.}
Our sliding window discards earlier frames beyond the attention sink and adjacent relay frames without explicit spatial memory, so future work could add external memory to keep scene consistency when revisiting earlier regions.
Moreover, our current conditioning only controls camera trajectories without object interaction, and we plan to extend our framework to richer action spaces with object and environment control.

\section*{LLM Usage Statement}
Large language models (specifically, Gemini, ChatGPT, and Claude) were used exclusively for language polishing, grammatical error correction, and improving the clarity and readability of the author-drafted text across the manuscript.
No LLMs or generative AI tools were used for research ideation, methodological formulation, code implementation, experimental design, data analysis, or result generation.
The authors have thoroughly reviewed and verified all revised text and take full responsibility for the integrity, accuracy, and originality of the work.

\section*{Acknowledgements}
J. Deng was supported by the Amazon Academic Grant. S. Zafeiriou and R. Zuo were funded by the EPSRC Project GNOMON (EP/X011364/1) and a Turing AI Fellowship (EP/Z534699/1).
The authors acknowledge the use of resources provided by the Isambard-AI National AI Research Resource (AIRR). Isambard-AI~\cite{mcintosh2024isambard} is operated by the University of Bristol and is funded by the UK Government's Department for Business, Innovation, Science and Trade via UK Research and Innovation; and the Science and Technology Facilities Council [ST/AIRR/I-A-I/1023].
The authors acknowledge the use of resources provided by the Zenith supercomputer, operated by the University of Cambridge and delivered in partnership with Dell Technologies and AMD. Zenith is funded by UK Research and Innovation (UKRI) under the UK AI Research Resource (AIRR; grant ST/Z000890/1), an initiative of the UK Government's Department for Business, Innovation, Science, and Trade, and the National Compute Resource (NCR; grant UKRI4064) programmes.
The authors also acknowledge computational resources and support provided by the Imperial College Research Computing Service (DOI:~10.14469/hpc/2232).

{
    \small
    \bibliographystyle{unsrtnat}
    \bibliography{main}
}

\clearpage
\setcounter{page}{1}
\twocolumn[{%
  \centering
  {\Large\textbf{\thetitle}\\
  \vspace{0.5em}Supplementary Material\\}
  \vspace{1.0em}
\begin{minipage}{\textwidth}
  \captionsetup{type=table}
  \centering
  \normalsize
  \caption{\textbf{Training cost of each stage.} All stages are trained on 16 H200 GPUs. Only the LTX-2.3-22B total includes the offline model.}
  \label{tab:implementation}
  \small
  \setlength{\tabcolsep}{0pt}
  \begin{tabular*}{\textwidth}{@{\extracolsep{\fill}}lcccccc}
    \toprule
    \multirow{2}{*}[-0.6ex]{\textbf{Stage}} & \multicolumn{3}{c}{\textbf{Wan2.2-TI2V-5B}} & \multicolumn{3}{c}{\textbf{LTX-2.3-22B}} \\
    \cmidrule(lr){2-4} \cmidrule(lr){5-7}
    & Iterations & GPU hours & Wall time & Iterations & GPU hours & Wall time \\
    \midrule
    Offline model & \multicolumn{3}{c}{taken from SolarWM-5B~\cite{huang2026solarwm}} & 23,000 & 1,038 & 64.9\,h \\
    Bidirectional relay continuation & 3,300 & 52 & 3.3\,h & 1,000 & 548 & 34.2\,h \\
    Self history rehearsal & 1,200 & 22 & 1.4\,h & 1,000 & 202 & 12.6\,h \\
    Vanilla distribution matching distillation & 50 & 2 & 0.1\,h & 100 & 36 & 2.2\,h \\
    Unrolled trajectory distribution matching & 650 & 37 & 2.3\,h & 1,750 & 919 & 57.5\,h \\
    \midrule
    Total & 5,200 & 113 & 7.1\,h & 28,850 & 2,743 & 171.4\,h \\
    \bottomrule
  \end{tabular*}
\end{minipage}

  \vspace{\dbltextfloatsep}
}]

\appendix
\section{Implementation Details}
\label{sec:supp_implementation}

\begin{figure*}[t]
  \centering
  \includegraphics[width=0.95\linewidth]{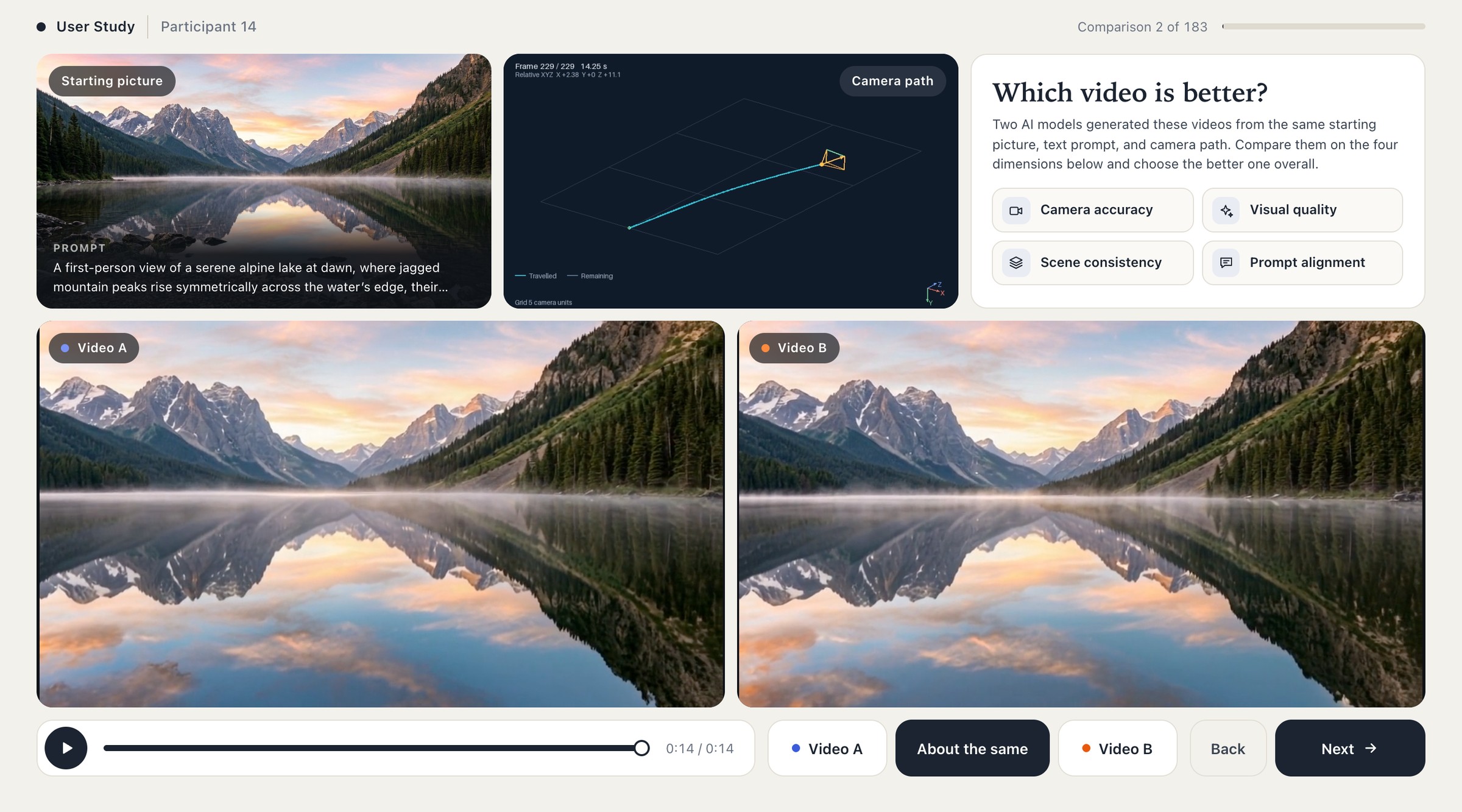}
  \caption{\textbf{Interface of the user study.} Each page shows the initial frame with its text prompt, the input camera trajectory, and the two videos. Raters judge camera accuracy, visual quality, scene consistency, and prompt alignment and choose the better video overall.}
  \label{fig:user_study}
\end{figure*}

Each base model goes through five stages, namely the offline model, bidirectional relay continuation, self history rehearsal, vanilla distribution matching distillation, and unrolled trajectory distribution matching.
\Cref{tab:implementation} reports the training cost of each stage.
All stages train on 16 H200 GPUs using SolarWM clips~\cite{huang2026solarwm} of nearly 15\,s at 16~FPS and 960$\times$544, and each stage starts from the exponential moving average (EMA) of the previous stage.
The optimizer is AdamW~\cite{loshchilov2019decoupled} with $\beta_1 = 0.9$, $\beta_2 = 0.999$, and no weight decay, and a shift of $\alpha$~\cite{esser2024scaling} maps a timestep $u \in [0, 1]$ to $\alpha u / (1 + (\alpha - 1) u)$.
Other symbols follow \cref{sec:supp_pseudo_code}.

\paragraph{Offline model.}
On Wan2.2-TI2V-5B~\cite{wan2025wan}, we take the bidirectional SolarWM-5B~\cite{huang2026solarwm} with camera control as the offline model.
On LTX-2.3-22B~\cite{hacohen2026ltx2}, we add camera control to the pretrained model ourselves by encoding the Pl\"ucker rays~\cite{he2025cameractrl} of every camera relative to the first frame into zero-initialized shifts and scales for the adaptive layer normalization~\cite{peebles2023scalable} of each DiT block.
Only this camera branch is trained while the DiT stays frozen, so the offline model reduces exactly to the pretrained LTX-2.3-22B whenever the camera condition is dropped.
The camera branch trains at a learning rate of $2 \times 10^{-5}$ with cosine decay and a batch size of 32, clips gradients at a norm of 1, keeps an EMA decay of 0.99, and draws timesteps uniformly under a shift of 5.

\paragraph{Bidirectional relay continuation.}
The relay DiT starts from the offline model and learns to continue relay windows from clean ground truth history at timesteps $t \sim p_t$, where $p_t$ is uniform under a shift of 5.
On Wan2.2-TI2V-5B, all parameters train at a peak learning rate of $1 \times 10^{-5}$ after 50 warmup iterations with cosine decay, a batch size of 64, and an EMA decay of 0.995.
On LTX-2.3-22B, the DiT stays frozen while the camera branch and a rank-384 LoRA~\cite{hu2021lora} initialized from the distilled LoRA of LTX-2.3 train at $2 \times 10^{-5}$ with cosine decay, a batch size of 512, and an EMA decay of 0.99, after which the LoRA is merged into the relay DiT.
Both clip gradients at a norm of 1.

\paragraph{Self history rehearsal.}
This stage fine-tunes all parameters of the relay DiT on rehearsed history at timesteps $\tau \sim p_\tau$, where $p_\tau$ is a logit-normal distribution~\cite{esser2024scaling} with zero mean and unit scale under a shift of 0.6 to favor lightly perturbed history.
It runs at a learning rate of $2 \times 10^{-6}$ with cosine decay, a gradient clipping norm of 1, and an EMA decay of 0.995, with batch sizes of 64 on Wan2.2-TI2V-5B and 128 on LTX-2.3-22B.
The resulting relay teacher serves as the frozen real critic of both distillation stages and initializes both the student and the fake critic of the next stage.

\paragraph{Vanilla distribution matching distillation.}
The 4-step student samples the timesteps $t_k = 5 u_k / (1 + 4 u_k)$ with $u_k = (5 - k) / 4$, and both critics are evaluated at timesteps $s \sim p_s$, where $p_s$ is uniform under the same shift of 5.
As in DMD~\cite{yin2024onestep}, each iteration updates the fake critic and the student once at constant learning rates of $1 \times 10^{-5}$ and $2 \times 10^{-6}$, with gradient clipping at a norm of 10, a student EMA decay of 0.98, and batch sizes of 64 and 128 on the two base models.
This stage takes only 0.1 and 2.2 hours in \cref{tab:implementation}, as the relay teacher already runs in the streaming regime of the student and DMD focuses on reducing steps.

\paragraph{Unrolled trajectory distribution matching.}
We attach a newly initialized trajectory head to the 4-step student.
The head reads every fourth relay DiT block on Wan2.2-TI2V-5B and every sixth on LTX-2.3-22B, both starting from the second block, and unrolls eight steps with $u_k = (9 - k) / 8$ under the same shift.
The fake critic gains a discriminator head.
The relay DiT, the trajectory head, the fake critic, and the discriminator head train at constant learning rates of $2 \times 10^{-6}$, $1 \times 10^{-5}$, $1 \times 10^{-5}$, and $1 \times 10^{-4}$, with the clipping norm, EMA decay, and batch sizes of the previous stage.
The student updates every $M = 3$ iterations on Wan2.2-TI2V-5B and $M = 5$ on LTX-2.3-22B, while the fake critic and the discriminator head update every iteration.

\paragraph{Discriminator head.}
Following APT~\cite{lin2025diffusion}, the discriminator head reads the fake critic features of the noised target tokens after blocks 4, 8, 12, 15, 18, 22, 25, and 29 of the 30 blocks on Wan2.2-TI2V-5B and after block 24 of the 48 blocks on LTX-2.3-22B, so the history $\tilde{H}$ and the conditioning $c$ reach it only through the fake critic.
At each of these blocks, one learned query attends to the features in a cross-attention and feed-forward block without positional encoding, text attention, or camera conditioning, and the fake critic embedding of the input timestep modulates this block through adaptive layer normalization.
All outputs are concatenated, normalized, and mapped to one logit per window by a zero-initialized linear layer.
The head sees $\hat{X}_k$ and $X$ noised at timesteps drawn uniformly from $[0.02, 0.98]$, and the GAN terms are weighted by $\lambda_D = \lambda_G = 0.1$.

\section{User Study}
\label{sec:supp_user_study}

The user study of the main paper involves 21 raters, who compare paired videos through the interface in \cref{fig:user_study}.
For each of the 160 prompts from the Simple and Hard splits of SANA-WM-Bench~\cite{zhu2026sanawm}, Relay Forcing is compared with each of the three baselines on the same base model at both horizons, and every such comparison receives two votes, one for each random seed, from two different raters who see Relay Forcing on opposite sides and are never told which method generated which video.
The resulting 3,840 votes are spread evenly, so each rater gives 182 or 183 votes, 15 or 16 for every baseline and horizon, in a random order.
A prompt counts as a win or a loss only when its two votes agree and as a tie otherwise, and the net win rate is the share of wins minus the share of losses among all 160 prompts.
All raters are members of our research group who volunteered for the study and agreed to the use of their votes.

\section{Pseudo Code}
\label{sec:supp_pseudo_code}

\begin{figure*}[t]
\captionsetup{hypcap=false}
\begin{minipage}[t]{\columnwidth}
\vspace{0pt}
\begin{algorithm}[H]
\caption{Self history rehearsal}
\label{alg:rehearsal}
\small
\begin{algorithmic}[1]
\Require relay DiT $v_\theta$
\State $(S, R, X, c) \gets$ window of a training clip
\State $H \gets (S, R)$
\State $\tau \sim p_\tau$, \ $\epsilon_h \sim \mathcal{N}(0, I)$
\State $H^\tau \gets (1 - \tau) H + \tau \epsilon_h$ \Comment{initial image stays clean}
\State $\tilde{H} \gets H^\tau - \tau\, \mathrm{sg}(v_\theta(H^\tau, \tau \mid \bar{c}))$ \Comment{Eq.~(2)}
\State $t \sim p_t$, \ $\epsilon \sim \mathcal{N}(0, I)$
\State $X^t \gets (1 - t) X + t \epsilon$
\State $\mathcal{L}_{\text{FM}} \gets \| v_\theta(X^t, t \mid \tilde{H}, c) - (\epsilon - X) \|_2^2$ \Comment{Eq.~(1)}
\State update $\theta$ with $\nabla_\theta \mathcal{L}_{\text{FM}}$
\end{algorithmic}
\end{algorithm}
\begin{algorithm}[H]
\caption{Streaming inference}
\label{alg:inference}
\small
\begin{algorithmic}[1]
\Require student $G_\theta$, sink $S$, conditioning $c_1, c_2, \dots$
\State $R_1 \gets \varnothing$
\For{$w = 1, 2, \dots$}
  \State $H_w \gets (S, R_w)$, \ $X_w^{t_1} \sim \mathcal{N}(0, I)$
  \State $(v_1, \dots, v_8) \gets G_\theta(X_w^{t_1} \mid H_w, c_w)$ \Comment{one relay DiT pass}
  \For{$k = 1, \dots, 8$}
    \State $X_w^{t_{k+1}} \gets X_w^{t_k} - (t_k - t_{k+1})\, v_k$ \Comment{Eq.~(3)}
  \EndFor
  \State $\hat{X}_w \gets X_w^{t_9}$ \Comment{decode and emit}
  \State $R_{w+1} \gets$ trailing frames of $\hat{X}_w$
\EndFor
\end{algorithmic}
\end{algorithm}
\end{minipage}\hfill
\begin{minipage}[t]{\columnwidth}
\vspace{0pt}
\begin{algorithm}[H]
\caption{Unrolled trajectory distribution matching}
\label{alg:tdm}
\small
\begin{algorithmic}[1]
\Require student $G_\theta$, critics $v_{\text{real}}$ and $v_\phi$, discriminator head $D_\psi$
\State $(X, \tilde{H}, c) \gets$ window with rehearsed history \Comment{as in Alg.~\ref{alg:rehearsal}}
\State unroll $X^{t_k}$ and $v_k$ from $X^{t_1} \sim \mathcal{N}(0, I)$ \Comment{as in Alg.~\ref{alg:inference}}
\State $\hat{X}_k \gets X^{t_k} - t_k v_k$ \Comment{clean estimates}
\State $\hat{\epsilon}_k \gets X^{t_k} + (1 - t_k)\, v_k$ \Comment{noise estimates}
\Statex \textbf{Critic update}
\State $s \sim p_s$, \ $k \gets$ step with $t_{k+1} \le s < t_k$
\State $X^s \gets (1 - s) \hat{X}_k + s\, \hat{\epsilon}_k$
\State $\mathcal{L}_\phi \gets \| v_\phi(X^s, s \mid \tilde{H}, c) - v_k \|_2^2$
\If{$k \ge 5$}
  \State $\mathcal{L}_\phi \gets \mathcal{L}_\phi + \lambda_D\, \mathrm{softplus}(D_\psi(\hat{X}_k))$
  \State $\mathcal{L}_\phi \gets \mathcal{L}_\phi + \lambda_D\, \mathrm{softplus}(-D_\psi(X))$
\EndIf
\State update $\phi$ and $\psi$ with $\nabla_{\phi, \psi} \mathcal{L}_\phi$
\Statex \textbf{Student update}, every $M$ iterations
\State $s \sim p_s$, \ $k \gets$ step with $t_{k+1} \le s < t_k$
\State $X^s \gets (1 - s)\, \mathrm{sg}(\hat{X}_k) + s\, \mathrm{sg}(\hat{\epsilon}_k)$
\State $\hat{X}_{\text{real}} \gets X^s - s\, v_{\text{real}}(X^s, s \mid \tilde{H}, c)$
\State $\hat{X}_{\text{fake}} \gets X^s - s\, v_\phi(X^s, s \mid \tilde{H}, c)$
\State $g \gets (\hat{X}_{\text{fake}} - \hat{X}_{\text{real}}) \,/\, \mathrm{mean}\, |\hat{X}_k - \hat{X}_{\text{real}}|$
\State $\mathcal{L}_\theta \gets \langle \mathrm{sg}(g), \hat{X}_k \rangle$ \Comment{DMD}
\If{$k \ge 5$}
  \State $\mathcal{L}_\theta \gets \mathcal{L}_\theta + \lambda_G\, \mathrm{softplus}(-D_\psi(\hat{X}_k))$ \Comment{GAN}
\EndIf
\State update $\theta$ with $\nabla_\theta \mathcal{L}_\theta$
\end{algorithmic}
\end{algorithm}
\end{minipage}
\end{figure*}

We summarize Relay Forcing in three algorithms that follow the notation and equation numbers of the main paper.
\Cref{alg:rehearsal,alg:tdm} operate on one window and omit its index $w$.
\Cref{alg:rehearsal} gives one training iteration of self history rehearsal, where $p_\tau$ and $p_t$ are the distributions of the history and target timesteps, while bidirectional relay continuation skips lines 3 to 5 and trains with the clean history $\tilde{H} = H$.
\Cref{alg:inference} gives streaming inference of the student $G_\theta$, the relay DiT with the trajectory head, which unrolls eight steps from one relay DiT pass per window.
As the sink and relay frames share this pass with the targets, no extra pass caches the history, and the trajectory head adds the remaining 0.58 NFE.
\Cref{alg:tdm} gives one iteration of unrolled trajectory distribution matching with the frozen real critic $v_{\text{real}}$, the fake critic $v_\phi$~\cite{yin2024onestep}, and the discriminator head $D_\psi$ on the fake critic~\cite{yin2024improved}.
Its rehearsal uses the relay DiT of $G_\theta$.
The critics are evaluated at a timestep $s \sim p_s$, and $\lambda_D$ and $\lambda_G$ weight the GAN terms.
As $p_s$ and the eight timesteps share the same shift, each step $k$ is drawn with probability $1/8$.
With the noise estimate $\hat{\epsilon}_k$, the critic input $X^s = X^{t_k} - (t_k - s)\, v_k$ lies on the Euler segment from $X^{t_k}$ to $X^{t_{k+1}}$, so both critics see states on the unrolled trajectory of the student rather than $\hat{X}_k$ with new noise, and the fake critic regresses the velocity $v_k$ of this segment.
$D_\psi$ adds noise to its input before scoring it, with the same timestep and noise for $\hat{X}_k$ and $X$ in the critic update.
It also receives the history $\tilde{H}$ and $c$, but only through the fake critic.

\end{document}